\documentclass[letterpaper]{article} 
\usepackage{aaai2027}  
\nocopyright
\usepackage[hyphens]{url}
\usepackage{graphicx}
\usepackage{natbib}
\usepackage{caption}
\usepackage{algorithm}
\usepackage{algorithmic}
\usepackage{booktabs}
\usepackage{multirow}
\usepackage{amsmath,amssymb,bm}
\newcommand{\Pq}{\mathcal{P}_q}
\newcommand{\df}{\operatorname{df}}
\newcommand{\GBR}{\textsc{GBR}}

\title{Reranking Misses the Bridge:\\ Diagnosing Multi-Hop RAG Failures with Grounded-Bridge Reranking}

\author{
    Jeewoo Yoon\textsuperscript{\rm 1},
    Seong Choi\textsuperscript{\rm 1},
    Jinyoung Han\textsuperscript{\rm 2}\corresponding
}
\affiliations{
    \textsuperscript{\rm 1}Raondata\quad
    \textsuperscript{\rm 2}Sungkyunkwan University\\
    jeewooyoon@raondata.ai, seongchoi@raondata.ai, jinyounghan@skku.edu
}

\begin{document}
\maketitle

\begin{abstract}
Retrieval-augmented generation (RAG) has become the standard recipe for
knowledge-intensive question answering, and its hardest setting is multi-hop QA,
where evidence must be chained across passages. However, the reranker that
selects which retrieved passages reach the reader often fails in this setting:
standard cross-encoders and listwise LLM rerankers are unstable or even harmful
on multi-hop queries. We trace this failure to the \emph{query-invisible
bridge}: a later-hop gold passage is relevant to an intermediate bridge entity
rather than to the query surface, so relevance-based rerankers demote or drop
gold that is already in the candidate pool; we confirm this diagnosis causally
with an oracle bridge-injection probe. To address this issue, we propose
Grounded-Bridge Reranking (\GBR{}), a training-free reranker that (i)~recovers
the bridge entity through a citation-backed reasoning chain in a single LLM
call, and (ii)~grounds the recovered bridge against the corpus through a
named-entity index with a global-frequency gate, promoting the query-invisible gold
into the top-5 with no extra LLM call and no graph. Extensive experiments with
four retrievers on six benchmarks, covering $7{,}255$ multi-hop, single-hop, and
news-domain queries, demonstrate that \GBR{} ranks first on recall@5 in every
evaluated retriever$\times$benchmark cell (by up to $15$ points over no
reranking, with the gain significant on every multi-hop cell) and is never significantly worse than any
baseline on F1, while decoding $3.5\times$ fewer tokens than listwise reranking.
\end{abstract}

\noindent Code and data are available at \url{https://github.com/jeewooyoon-raondata/GBR-AAAI27}.
This is the extended version of the AAAI-27 paper, including
Appendices~A--J (Tables~6--16, Figures~3--4), which the proceedings
version omits.

\section{Introduction}
Retrieval-augmented generation (RAG) grounds large language models in external
evidence and has become the standard recipe for knowledge-intensive question
answering \citep{rag2020,fid2021,dpr2020,ragsurvey2023}. Its hardest setting is multi-hop QA, where
answering requires chaining facts across several passages: identifying an
intermediate \emph{bridge} entity in one passage and using it to locate the next.
A RAG pipeline has two levers: a first-stage retriever gathering a candidate
pool, and a reranker selecting the few passages that reach the reader.
Much recent effort has gone into stronger multi-hop retrievers
\citep{proprag2025,hipporag2024,hipporag2_2025,hoprag2025,kgp2024,hgrag2026}; in this work we
turn to the other, under-examined lever: the reranker.

Modern multi-hop RAG retrievers (e.g.\ PropRAG, HippoRAG2) place most of the gold
in their top-50 candidate pool (top-50 recall $\approx$$97$--$99\%$ on HotpotQA \citep{hotpotqa2018} and
$\approx$$75$--$85\%$ on the harder MuSiQue \citep{musique2022} across our retrievers). Yet recall at
the top-5 actually passed to the reader is far lower: on PropRAG the
recall@50$-$recall@5 gap on the Wikipedia benchmarks is $+9$ to $+24$ points.
The dominant \emph{recoverable} bottleneck of multi-hop RAG today is thus
\emph{selection} (reranking), not \emph{retrieval}. The standard rerankers for this step, cross-encoders and listwise LLMs
\citep{rankgpt2023,rankzephyr2023,bge2023}, are unstable here: the
cross-encoder frequently underperforms the no-rerank baseline, and listwise
reranking helps only sporadically. This is our target regime: the gold is in
the pool, and the headroom is unclaimed.

To understand this failure, consider how a multi-hop answer is structured: each
later-hop passage is relevant to a \emph{bridge entity} rather than to the query.
For ``What government position was held by the actor who played Corliss Archer in
\emph{Kiss and Tell}?'' (from HotpotQA), the bridge is
\emph{Shirley Temple}, and the gold passage
``Shirley Temple served as Chief of Protocol'' shares none of the query's surface
terms, so a relevance reranker ranks it below query-similar distractors. We term
this the \emph{query-invisible bridge} and make it precise with three
measurements: the bottleneck is selection, not retrieval; low-overlap gold is
ranked deeper; and cross-encoders actively remove gold from the top-5. We then
confirm the diagnosis causally: injecting
the oracle bridge into the query restores the demoted gold, while a matched
control entity does not.

The remedy follows directly. If the bridge is invisible to query matching, we
make it \emph{explicit}: the model names the bridge entity and reasons through
it, and we ground that entity against the corpus---an entity-occurrence
question answered by a named-entity index and a frequency statistic, with
neither a graph nor a second LLM call. \GBR{} thus changes the reranking
objective from query relevance to bridge-conditional chain completion.

\begin{figure}[t]
\centering
\includegraphics[width=\columnwidth]{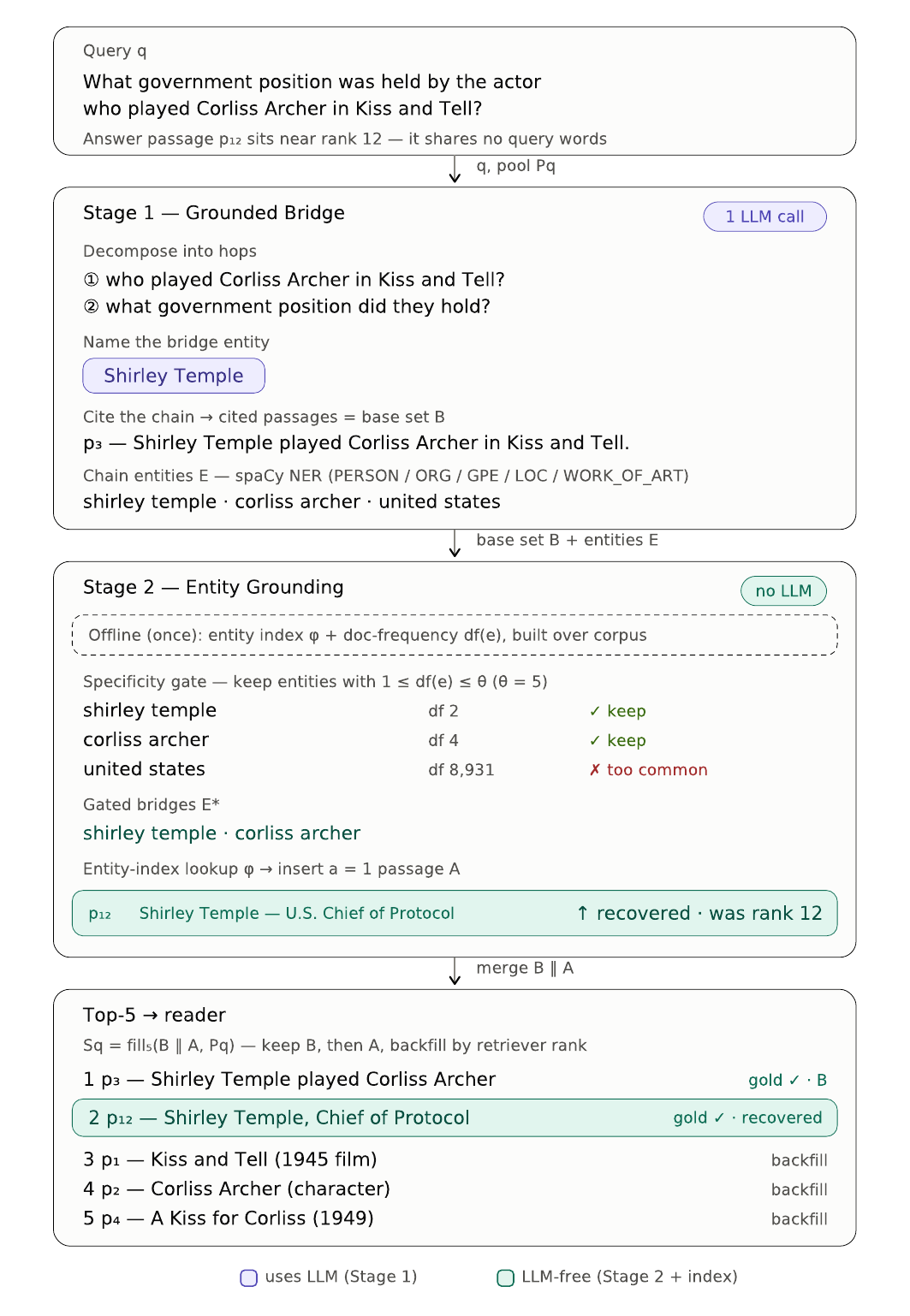}
\caption{\GBR{} overview: a single-call Grounded Bridge stage plus an LLM-free
entity-grounding stage; training-free and retriever-orthogonal. The figure
shows five of the ten entity types of \S\ref{sec:method}.}
\label{fig:overview}
\end{figure}

We therefore propose \emph{Grounded-Bridge Reranking} (\GBR{}), a training-free,
post-retrieval reranker that (1)~recovers the bridge entity through a
citation-backed reasoning chain in a single LLM call (the Grounded Bridge stage), and (2)~grounds the bridge
within the candidate pool using corpus-global entity statistics, with no LLM (the entity-grounding stage;
Figure~\ref{fig:overview}). \GBR{} is
\emph{orthogonal} to the retriever: it operates on any candidate list and adds
gains even on top of graph-based retrievers. Across four retrievers and six
benchmarks (single-hop evaluated on PropRAG), \GBR{} wins recall@5 on all 48 Wikipedia multi-hop
comparisons (4 retrievers $\times$ 3 benchmarks $\times$ 4 baselines; $p{<}.001$, paired
bootstrap), and on all 16 MultiHop-RAG comparisons, and is never significantly
worse than any baseline on F1.

\noindent We summarize our contributions as follows:
\begin{itemize}
\item We \emph{diagnose and quantify} why standard rerankers fail on multi-hop
RAG (the query-invisible bridge): the bottleneck is selection, not retrieval
(recall@50$-$recall@5 up to $+24$ points on Wikipedia, $+46$ on news), and relevance rerankers systematically
demote, and even drop, the low-overlap bridge gold. An oracle bridge-injection
probe establishes the cause, not just the correlation.
\item We propose \GBR{}, a training-free, retriever-orthogonal reranker whose
\emph{workhorse} is a single-call, bridge-aware selection (chaining) and whose
\emph{LLM-free} second stage grounds the recovered bridge by a named-entity index
lookup: the bridge recovery graph retrievers obtain by propagation needs
neither a graph nor a second LLM call.
\item With paired-bootstrap testing across four retrievers and six
benchmarks, \GBR{} is robustly best (48/48 Wikipedia multi-hop recall@5 wins, 16/16
on MultiHop-RAG, 0 significant F1 losses).
\item We characterize the realizable ceiling of fixed-pool reranking and show its
residual coincides with the query-invisible bridge.
\end{itemize}

\section{Related Work}
\subsection{Reranking}
Rerankers reorder a first-stage candidate pool before it reaches the reader.
\citet{monobert2019} and \citet{bge2023} train cross-encoders that score each
query--passage pair independently; \citet{monot5} and \citet{rankt5} fine-tune T5 with ranking
objectives; and \citet{rankgpt2023} and \citet{rankzephyr2023} prompt or fine-tune an LLM to
generate a permutation of the candidates from a single context. A recent line adds chain-of-thought reasoning to the reranker itself
\citep{rank1_2025,rankr1_2025}; selection matters because readers exploit
long, noisy contexts poorly \citep{lostmiddle2024}.
However, all of these, reasoned or not, judge each candidate by its relevance
\emph{to the query}, so a later-hop passage relevant only through a bridge
entity, sharing no surface terms with the query, is ranked low. \citet{promptrank2023} extend reranking to multi-hop by scoring
enumerated passage \emph{paths}, one few-shot LM call per path; \GBR{} instead
makes one zero-shot call over the unchanged pool. Closer to us, \citet{setr2025} move beyond
relevance with SetR, reframing the step as \emph{set selection}: a model distilled
from a GPT-4o teacher uses chain-of-thought to identify a query's information
requirements and pick a subset jointly covering them. Their selection is coverage-driven,
however, with no explicit bridge-entity recovery---the mechanism we add.

\subsection{Multi-hop and iterative retrieval}
A line of multi-hop retrievers enriches the candidate pool before reranking.
\citet{proprag2025} build proposition graphs, \citet{hipporag2024,hipporag2_2025}
phrase graphs, and \citet{hoprag2025} a passage graph, propagating over them to
pull bridge passages into the pool; \citet{kgp2024} and \citet{hgrag2026} build
knowledge-graph prompts and hypergraphs for multi-document and multi-hop QA, all
on top of first-stage dense retrieval \citep{dpr2020,colbert2020}. A
separate line closes hops by re-retrieving: \citet{mdr2021} re-encode the query
with the first-hop passage to fetch the next hop; \citet{ircot2023},
\citet{selfask2023}, and \citet{react2023} variously interleave
reasoning, query decomposition, and re-retrieval, while Self-RAG
\citep{selfrag2023} learns when to retrieve and Search-R1 \citep{searchr1_2025}
trains the interleaved search policy by reinforcement learning. A concurrent
preprint, BridgeRAG \citep{bridgerag2026}, conditions \emph{re-retrieval} on a
predicted bridge, building a second-hop pool with per-candidate LLM judging; and
\citet{rsfgllm2026} bridge the same query--bridge semantic gap \emph{inside}
knowledge-graph QA, propagating soft relevance across the graph's bridge nodes. These methods act on the
first-stage pipeline; we operate post-retrieval, over the existing pool. Bridge-conditional relevance is thus
long-standing; what we claim is the diagnosis, with causal evidence, that
fixed-pool rerankers \emph{demote} bridge gold already retrieved, and a
single-call fixed-pool remedy with no path enumeration, re-retrieval, or
per-candidate calls.

\subsection{Entities for retrieval}
A long line of work links text to entities and uses entity overlap as a retrieval
signal: \citet{edrm2018} inject knowledge-graph entities into neural ranking, and
\citet{genre2021} retrieve entities autoregressively. A related idea reformulates
the query to recruit more query-similar passages, via pseudo-relevance feedback
\citep{rm2001} or LLM query expansion \citep{hyde2023,query2doc2023}. However,
these approaches expand the query or treat entities as a ranking signal,
whereas bridge passages are by construction not query-similar: feedback
expansion reads terms from the query-similar top ranks, and an LLM expander
never sees the pool. We instead use entities only as a grounding target for
the LLM-recovered bridge, read from the candidates and gated by global corpus
rarity---a constant-time per-passage lookup over the pool.

\section{Diagnosis}
\label{sec:diag}
\textbf{Formalization.} The utility of a later-hop gold passage $p$ is
conditioned on the bridge $b$: $u(p)\approx P(p\in\text{gold}\mid q,b)$. A
standard reranker estimates $s(p)\approx P(p\in\text{gold}\mid q)$ from
query--passage surface match alone; when $b\notin q$, the match carries no
bridge signal and $s(p)\ll u(p)$: query relevance underestimates utility.

\textbf{Measurement setup.} We use the retriever's ordered top-50 pool and the
gold labels. Lexical overlap is the Jaccard similarity of query and gold
content words (lowercased, stopword-removed, length $\geq 3$); rank is pool
position; correlations are Pearson. Numbers are over $n{=}1000$ queries per Wikipedia benchmark
($2{,}000$--$2{,}650$ gold passages each) and $n{=}2255$ for MultiHop-RAG.

\begin{figure}[t]
\centering
\includegraphics[width=\columnwidth]{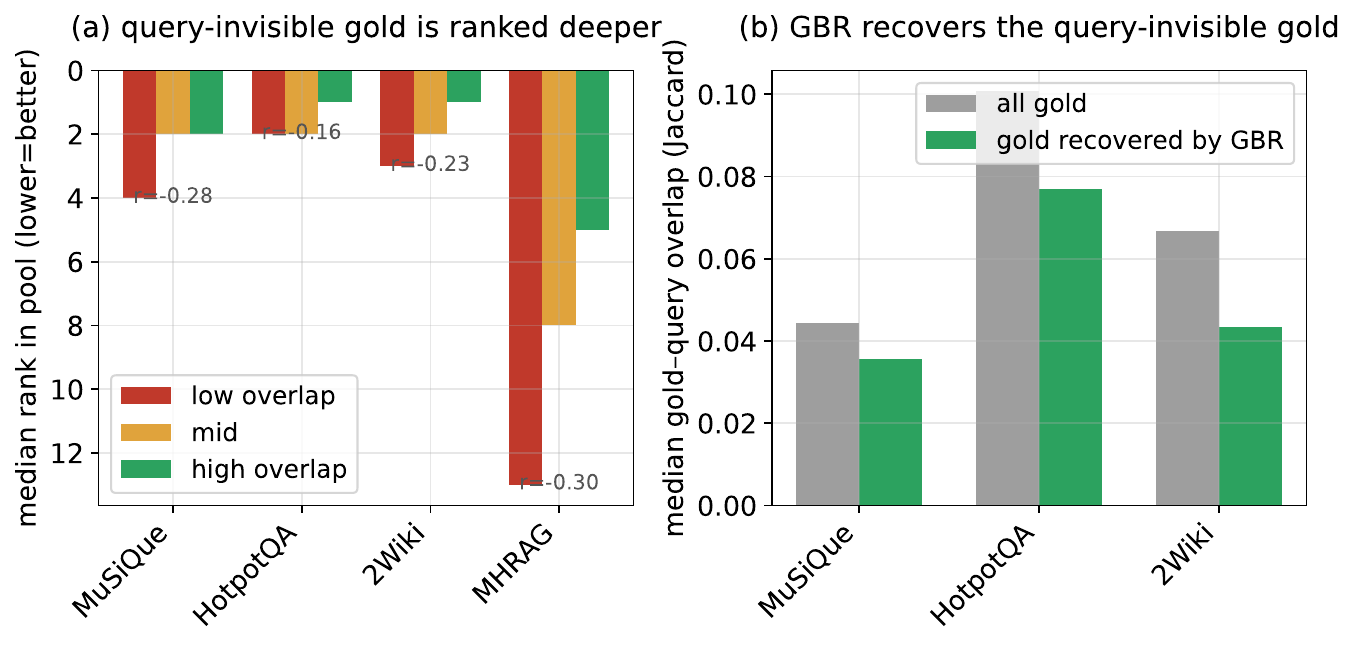}
\caption{The query-invisible bridge and its remedy. \textbf{(a)} Low query-overlap
gold is ranked deeper in the pool, across the three Wikipedia benchmarks and, more
strongly, MultiHop-RAG (MHRAG). \textbf{(b)} The gold \GBR{} (\S\ref{sec:method})
recovers over the no-rerank base has \emph{lower} query overlap than average gold (three Wikipedia
benchmarks): exactly the passages a relevance reranker leaves behind. MHRAG is
excluded from (b); see \S\ref{sec:analysis}.}
\label{fig:c1}
\end{figure}

\textbf{Findings.} Table~\ref{tab:c1} reports three measurements on PropRAG over
three Wikipedia multi-hop benchmarks plus MultiHop-RAG (last column; the news
domain is discussed below).
\textbf{(i) Selection, not retrieval.} On the Wikipedia benchmarks, recall@50
exceeds recall@5 by $+9.2$ to $+24.2$ points, and $9$--$31\%$ of the gold that reaches the top-50
pool sits at ranks 6--50: present in the pool but cut by the top-5 selection, hence recoverable
by better selection rather than by more retrieval.
\textbf{(ii) Query-invisible gold ranks deeper.} Gold--query overlap correlates
negatively with rank (a modest but consistent
$-0.16$ to $-0.28$); binning by overlap, low-overlap gold has median rank $2$--$4$
versus $1$--$2$ for high-overlap gold (Figure~\ref{fig:c1}a). Low surface overlap is a
signature of a bridge-conditional passage. The signal is not encoder-specific: in a controlled pure-dense setup,
re-embedding MuSiQue with a different-family encoder (BGE-large-en-v1.5;
\citealp{bge2023}) closely reproduces it---corr $-0.255$ versus $-0.273$ for
our retrievers' shared e5---with the same gradient.
\textbf{(iii) Cross-encoders demote gold.} Passing the pool through a cross-encoder
\emph{reduces} the expected number of gold in the top-5 relative to no reranking
(a small but uniform $-0.04$ to $-0.10$ per query); the effect is larger on
recall@5 (e.g.\ 2Wiki drops from $80.5$ to $75.2$). A relevance reranker thus
hurts on multi-hop atop a strong first-stage ordering
(Table~\ref{tab:main} broadens this across retrievers).

\textbf{The miss is the later hop.} MuSiQue annotates an ordered decomposition in
which each step's question refers to the previous step's answer---the bridge.
Splitting gold by hop position confirms the diagnosis directly: the first-hop
passage, named in the query, appears in the top-5 for $83.5\%$ of queries at median
pool-rank $1$, whereas the last-hop passage, reachable only through the bridge
entity, sits at median rank $4$ and appears only $60.9\%$ of the time, a
$22.6$-point gap. Signals~(i) and~(ii) thus concentrate where our account
predicts: the bridge-dependent hop.

\textbf{The cause is the missing bridge (causal probe).} Signs (i)--(iii) are
observational, so we close the causal chain with an intervention: on the
recoverable MuSiQue subset ($\ge$2 hops, annotated bridge, last-hop gold in the
pool; $n{=}768$), we append \emph{only} the annotated bridge entities to the
query and re-score the same pool with the same cross-encoder; a control appends
another query's annotated bridges, matching the true bridges' length,
entity-type, and corpus-frequency distribution. The oracle bridge restores the
demoted last-hop gold (top-5 hit $54.2\%{\to}74.6\%$, median rank $5{\to}2$),
the control does not ($51.3\%$), and the query-visible first-hop gold barely
moves under either (Table~\ref{tab:probe}): the demotion is \emph{attributable to the
missing bridge terms}, not to hard-negative crowding or gold quality.
The probe is an oracle diagnosis, not a method, and it bounds the remedy: a
quarter of the last-hop gold stays outside the top-5 even given the oracle
bridge; and the effect is not mere lexical injection, persisting in the $24.9\%$
of cases where the bridge never appears verbatim in the gold passage. The probe replicates on 2Wiki (evidence-triple bridges, $n{=}247$):
top-5 hit $43.7{\to}98.8\%$ under the oracle bridge, $41.3\%$ under the
control.

The same three signs hold, (i) and (ii) more strongly, on the news-domain
MultiHop-RAG (Table~\ref{tab:c1}, last column; Figure~\ref{fig:c1}a): the
selection gap widens to $+45.7$ and the invisibility correlation to $-0.30$. A fourth signature,
however---\GBR{} \emph{selectively} recovering the most-invisible gold
(\S\ref{sec:analysis})---does \emph{not} reproduce there. The
query-invisibility \emph{phenomenon} generalizes beyond Wikipedia, but
MultiHop-RAG's low-overlap gold arises from multi-evidence aggregation, not a
single bridge,
so our remedy manifests as broad coverage there. MultiHop-RAG thus tests the
diagnosis's \emph{generality}; the single-bridge \emph{mechanism} is
established on Wikipedia (hence the separate counts, 48/48 and 16/16).

\begin{table}[t]
\centering\small\setlength{\tabcolsep}{2pt}
\begin{tabular}{lcccc}
\toprule
Measurement & MuSiQue & HotpotQA & 2Wiki & MHRAG \\
\midrule
\textbf{(i)} recall@50$-$@5 & $+24.2$ & $+9.2$ & $+15.5$ & $+45.7$ \\
\quad miss at rank 6--50 & 31\% & 9\% & 19\% & 61\% \\
\textbf{(ii)} corr(overlap, rank) & $-0.28$ & $-0.16$ & $-0.23$ & $-0.30$ \\
\textbf{(iii)} gold@5, base$\to$CE & $-0.06$ & $-0.04$ & $-0.10$ & $-0.04$ \\
\bottomrule
\end{tabular}
\caption{Quantifying the query-invisible bridge (PropRAG). Gold is in the pool but dropped at
top-5 (i); query-invisible gold is ranked deeper (ii); cross-encoders demote gold
(iii). The pattern extends to the news-domain MultiHop-RAG (MHRAG, last column);
correlations are Pearson; see the text for caveats.}
\label{tab:c1}
\end{table}

\begin{table}[t]
\centering\small\setlength{\tabcolsep}{4pt}
\begin{tabular}{lcccc}
\toprule
& \multicolumn{2}{c}{last-hop gold} & \multicolumn{2}{c}{first-hop gold}\\
\cmidrule(lr){2-3}\cmidrule(lr){4-5}
Query & rank & top-5 (\%) & rank & top-5 (\%) \\
\midrule
original & 5 & 54.2 & 1 & 85.8 \\
$+$ oracle bridge & \textbf{2} & \textbf{74.6} & 1 & 86.9 \\
$+$ control entity & 5 & 51.3 & 1 & 84.8 \\
\bottomrule
\end{tabular}
\caption{Causal probe (MuSiQue/PropRAG, cross-encoder re-scoring, $n{=}768$):
appending only the annotated bridge entities to the query restores the demoted
last-hop gold (median rank / top-5 hit); a length-matched control does not, and
the query-visible first-hop gold is essentially unmoved---the demotion is
\emph{caused} by the missing bridge.}
\label{tab:probe}
\end{table}

\section{Method}
\label{sec:method}
\subsection{Problem setup}
For a query $q$, a retriever $R$ returns a score-ordered candidate list
$\Pq=(p_{(1)},\dots,p_{(N)})$ of passages drawn from a corpus $\mathcal{C}$,
$N{=}50$. We select an ordered subset $S_q$, $|S_q|{=}k{=}5$, for the reader.

\subsection{Stage 1: Grounded Bridge (GB)}
A language model $\mathcal{M}$ emits a citation-bearing reasoning chain
$\tau=\mathcal{M}(q,\Pq)$ in a single zero-shot call (prompt in
Appendix~F). We extract the cited passages $\mathrm{cit}(\tau)$ and the chain
entities $E(\tau)$ with an off-the-shelf spaCy NER tagger
(\texttt{en\_core\_web\_sm}), keeping mentions of ten entity types
(PERSON, ORG, GPE, LOC, WORK\_OF\_ART, FAC, EVENT, NORP, PRODUCT, LAW) of length
$\ge 4$ characters and discarding date patterns; surface forms are
lowercase-normalized, with no entity linking or coreference resolution. The base set is $B{=}\mathrm{cit}(\tau)$; if the chain cites no
passage, we fall back to the top-5 that $\mathcal{M}$ proposes directly, still an
LLM selection rather than the retriever's relevance order. The GB stage selects by
\emph{chain completion}, not by the query-relevance score $s(\cdot)$.

\subsection{Stage 2: Entity grounding (LLM-free)}
Stage~2 is a lightweight, optional refinement: at no LLM cost it recovers a
residual of the hardest query-invisible bridges that Stage~1 leaves below the
top-5---a footprint small \emph{by construction}, since chaining already
resolves the easier queries. Once, offline, we build a corpus named-entity index
$\phi:\mathcal{C}\to 2^{\mathcal{E}}$ (mapping each corpus passage to its set of
entities from the vocabulary $\mathcal{E}$, using the same tagger and
normalization as Stage~1, so chain and corpus entities match by surface form)
and the global document frequency $\df(e)=|\{p\in\mathcal{C}:e\in\phi(p)\}|$,
both independent of $R$. A specificity
gate keeps only discriminative bridges: $E^{*}(\tau)=\{e\in E(\tau): 1\le
\df(e)\le\theta\}$, $\theta{=}5$. We insert up to $a{=}1$ pool passages that
contain a gated bridge, $A=(p\in\Pq\setminus B: \phi(p)\cap E^{*}(\tau)\neq
\varnothing)_{[:a]}$, scanning $\Pq$ in retriever order, giving $B'=B\,\Vert\,A$
($\Vert$: order-preserving, de-duplicated concatenation). Where the
graph-augmented retrievers of \S\ref{sec:exp} \emph{propagate} over a graph to
pull bridge passages into the pool, Stage~2 \emph{promotes} bridge passages
already there, by their entity content---no graph built or traversed, no LLM
call. \GBR{} thus remains a fixed-pool reranker (its recall ceiling is the
pool's), never enlarging the candidate set.

\noindent\textbf{Selection.} $S_q=\operatorname{fill}_k(B',\Pq)$: $B'$ keeps
chain-citation order, truncated at $k$ and backfilled in retriever order
(citations rarely exhaust the budget: $|B|{\ge}5$ on $0.9\%$ of queries);
Algorithm~\ref{alg:gbr} summarizes the procedure.
\textbf{Single-hop} has no bridge, so in our single-hop runs we close the gate
($\theta{=}0$), reducing \GBR{} to GB-core (Stage~1 alone, no grounding;
non-regression). The switch is not load-bearing: leaving the gate open
($\theta{=}5$) changes single-hop recall@5 by only $+0.39$ (NQ) and $+0.25$
(PopQA), so no hop-count oracle is required.

\noindent\textbf{Walkthrough.} For the \emph{Kiss and Tell} query, GB
decomposes it into (who played Corliss Archer?) $\to$ (their government
post?), names the bridge \emph{Shirley Temple}, and cites the hop-1 passage;
the corpus-rare bridge passes the gate, and Stage~2 inserts the
query-invisible hop-2 gold ``Shirley Temple served as Chief of Protocol.''

\noindent\textbf{Design rationale.} The gate is keyed to
the \emph{global} document frequency, not the pool frequency: corpus-wide
rarity is retriever-independent and screens out common entities (e.g.\ a
country). And grounding is an $O(1)$ per-passage
occurrence test that applies equally to a pure dense retriever. Although its
aggregate gain is bounded by the small
residual Stage~1 leaves, grounding recovers $63\%$ of the affected gold when its
preconditions hold (\S\ref{sec:analysis}), at no LLM cost.

\noindent\textbf{Cost.} One LLM call per query (Stage~1) plus the reader; Stage~2
is pure hash lookups. Offline indexing is one named-entity pass over the corpus,
reused across retrievers. Hyperparameters: $N{=}50$, $k{=}5$, $\theta{=}5$,
$a{=}1$, min.\ entity length $4$ (no per-dataset tuning).

\begin{algorithm}[t]
\caption{Grounded-Bridge Reranking (\GBR{})}
\label{alg:gbr}
\begin{algorithmic}[1]
\STATE \textbf{Offline (once):} build $\phi(\cdot)$, $\df(\cdot)$ over corpus
\STATE $\tau \gets \mathcal{M}(q,\Pq)$ \hfill // single LLM call
\STATE extract cited passages $\mathrm{cit}(\tau)$ and chain entities $E(\tau)$ from $\tau$
\STATE $B \gets \mathrm{cit}(\tau)$ \textbf{if} nonempty \textbf{else} fallback
\STATE $E^{*}\gets\{e\in E(\tau): 1\le \df(e)\le\theta\}$
\STATE $A \gets (p\in\Pq\setminus B: \phi(p)\cap E^{*}\neq\varnothing)_{[:a]}$
\STATE \textbf{return} $\operatorname{fill}_k(B\,\Vert\,A,\ \Pq)$
\end{algorithmic}
\end{algorithm}

\section{Experiments}
\label{sec:exp}
\textbf{Backbone.} To compare all methods fairly we fix an accessible backbone:
the e5 embedder \texttt{multilingual-\allowbreak e5-\allowbreak large-\allowbreak instruct} \citep{e5instruct2024,me5_2024}
(shared by every retriever, so differences
come from the method, not the encoder) and Qwen2.5-14B-Instruct-AWQ \citep{qwen2024} as both reader and LLM reranker,
run at temperature $0$ (rerankers zero-shot; the reader uses a fixed one-shot
chain-of-thought demonstration, \citealp{cot2022}). Each retriever returns a
top-50 pool; every reranker selects top-5 for the reader. We report
recall@5 (the per-query fraction of gold passages in the top-5, macro-averaged
over queries) and QA F1/EM with standard SQuAD normalization.
Every reported number comes from a single temperature-$0$ (greedy) run per
configuration; significance uses the paired bootstrap described below. All
experiments run on one NVIDIA A100 (80\,GB); software versions are pinned in
the released code.

\textbf{Benchmarks.} We use six benchmarks (Table~\ref{tab:datasets}). Three are
multi-hop---MuSiQue \citep{musique2022}, HotpotQA \citep{hotpotqa2018}, and
2WikiMultiHopQA (2Wiki) \citep{twowiki2020}---and two are single-hop, NQ \citep{nq2019} and
PopQA \citep{popqa2023}, included only to test non-regression (run on
PropRAG); for these five we adopt the standard $1{,}000$-query splits and
corpora of the HippoRAG/2--PropRAG line
\citep{hipporag2024,hipporag2_2025,proprag2025}. The sixth, MultiHop-RAG \citep{multihoprag2024}, is a news-domain
benchmark whose $609$ articles we segment into sentence-based $256$-word chunks and
on which we score the $2{,}255$ answerable queries (null queries excluded; inference/comparison/temporal
$=816$/$856$/$583$). Gold passages are each dataset's annotated supporting passages
(for MultiHop-RAG, the chunks containing the evidence facts).

\begin{table}[t]
\centering\small\setlength{\tabcolsep}{3pt}
\begin{tabular}{llcrrc}
\toprule
Benchmark & Type & Hops & \#Q & \#Psg & Gold/q \\
\midrule
MuSiQue & multi-hop & 2--4 & 1{,}000 & 11{,}656 & 2.65 \\
HotpotQA & multi-hop & 2 & 1{,}000 & 9{,}811 & 2.00 \\
2WikiMultiHopQA & multi-hop & 2/4 & 1{,}000 & 6{,}119 & 2.47 \\
NQ & single-hop & 1 & 1{,}000 & 9{,}633 & 3.79 \\
PopQA & single-hop & 1 & 1{,}000 & 8{,}676 & 2.08 \\
MultiHop-RAG & news & --- & 2{,}255 & 4{,}216 & 2.70 \\
\bottomrule
\end{tabular}
\caption{Benchmark statistics. \#Q = evaluation queries; \#Psg = retrieval-corpus
passages ($256$-word chunks for MultiHop-RAG); Gold/q = mean gold passages per
query.}
\label{tab:datasets}
\end{table}

\textbf{Retrievers.} To test retriever-orthogonality we run on four first-stage
retrievers built on the same e5 embedder: a pure dense retriever (Dense, no graph)
and three graph-augmented retrievers (PropRAG, HippoRAG2, HopRAG) that propagate over
proposition/phrase/passage graphs, each running its released implementation
with e5 substituted as the shared encoder (see the released code).

\textbf{Baselines.} We compare against four baselines, each selecting five passages from the
same top-50 pool. (i)~base: the retriever's top-5 with no reranking, the no-rerank
floor. (ii)~bge-reranker-large \citep{bge2023}: a strong supervised cross-encoder
that scores each query--passage pair independently and keeps the five highest.
(iii)~RankGPT@14B \citep{rankgpt2023}: single-window listwise reranking in
which our Qwen2.5-14B reads all $50$ candidates in one context and emits a
permutation (same single-context budget as the other LLM rerankers).
(iv)~SetR-ZS: SetR's \citep{setr2025} information-requirement instructions,
verbatim, run zero-shot on the same backbone within our shared candidate
scaffold---a training-free, apples-to-apples stand-in for the set-selection
paradigm (no public SetR checkpoint exists, and its distillation data derive
from rank\_zephyr: MS MARCO-style supervision with no multi-hop signal). Significance
throughout uses a two-sided paired bootstrap (10k resamples) of the per-query
metric difference, with wins judged at $\alpha{=}.05$; we write \emph{tie} for a
non-significant difference, claiming no equivalence.

\begin{table*}[t!]\centering\small\setlength{\tabcolsep}{3pt}
\begin{tabular}{ll ccc ccc ccc ccc}
\toprule
& & \multicolumn{3}{c}{MuSiQue} & \multicolumn{3}{c}{HotpotQA} & \multicolumn{3}{c}{2Wiki} & \multicolumn{3}{c}{MultiHop-RAG}\\
\cmidrule(lr){3-5}\cmidrule(lr){6-8}\cmidrule(lr){9-11}\cmidrule(lr){12-14}
Retriever & Method & R@5 & F1 & EM & R@5 & F1 & EM & R@5 & F1 & EM & R@5 & F1 & EM\\\midrule
\multirow{5}{*}{PropRAG} & base & 60.8 & 31.0 & 21.2 & 89.3 & 63.6 & 47.2 & 80.5 & 48.5 & 31.6 & 33.3 & 46.3 & 42.0\\
 & bge & 57.5 & 30.3 & 20.1 & 87.2 & 61.5 & 45.6 & 75.2 & 42.8 & 26.7 & 30.0 & 44.3 & 38.9\\
 & RankGPT & 59.9 & 34.5 & 24.7 & 89.4 & 63.4 & 47.3 & 88.8 & 57.0 & 39.0 & 30.6 & 44.7 & 39.8\\
 & SetR-ZS & 64.9 & 34.9 & 24.3 & 92.2 & \textbf{66.7} & \textbf{50.0} & 83.8 & 51.3 & 33.6 & 34.9 & 46.1 & 41.8\\
 & \GBR{} & \textbf{67.2} & \textbf{38.2} & \textbf{26.8} & \textbf{94.5} & 66.5 & 49.5 & \textbf{90.7} & \textbf{58.2} & \textbf{40.1} & \textbf{38.7} & \textbf{47.7} & \textbf{42.7}\\
\midrule
\multirow{5}{*}{Dense} & base & 55.2 & 27.6 & 18.3 & 87.1 & 62.4 & 46.9 & 70.9 & 40.2 & 25.8 & 33.6 & 45.1 & 40.1\\
 & bge & 56.0 & 27.2 & 16.3 & 86.1 & 60.6 & 44.9 & 71.0 & 40.5 & 25.8 & 30.1 & 44.4 & 39.4\\
 & RankGPT & 56.9 & 30.5 & 20.1 & 87.5 & 62.6 & 46.4 & 76.3 & 45.3 & 29.1 & 30.0 & 44.8 & 40.4\\
 & SetR-ZS & 58.5 & 29.7 & 20.0 & 90.0 & 63.8 & 48.1 & 74.7 & 44.1 & 29.1 & 34.2 & 45.3 & 40.6\\
 & \GBR{} & \textbf{62.1} & \textbf{33.2} & \textbf{23.4} & \textbf{93.3} & \textbf{66.2} & \textbf{49.5} & \textbf{78.4} & \textbf{47.2} & \textbf{30.6} & \textbf{37.4} & \textbf{46.6} & \textbf{41.4}\\
\midrule
\multirow{5}{*}{HopRAG} & base & 51.0 & 26.2 & 16.7 & 87.5 & 61.3 & 44.9 & 71.9 & 42.3 & 28.3 & 34.8 & 45.4 & 41.0\\
 & bge & 54.5 & 27.9 & 17.7 & 86.5 & 60.6 & 45.1 & 71.5 & 38.8 & 23.8 & 29.8 & 43.9 & 38.7\\
 & RankGPT & 56.9 & 32.3 & 22.8 & 89.3 & 63.0 & 46.3 & 82.8 & \textbf{50.1} & \textbf{33.6} & 31.0 & 44.8 & 40.2\\
 & SetR-ZS & 57.6 & 29.9 & 20.1 & 91.3 & 64.7 & 48.3 & 77.0 & 47.1 & 31.6 & 34.7 & 45.3 & 40.8\\
 & \GBR{} & \textbf{61.1} & \textbf{33.4} & \textbf{23.4} & \textbf{93.5} & \textbf{67.1} & \textbf{49.9} & \textbf{84.5} & 49.9 & 32.9 & \textbf{38.1} & \textbf{46.8} & \textbf{41.9}\\
\midrule
\multirow{5}{*}{HippoRAG2} & base & 49.6 & 26.3 & 17.0 & 75.0 & 54.8 & 40.7 & 77.3 & 47.4 & 30.6 & 29.2 & 45.4 & 41.2\\
 & bge & 55.0 & 27.6 & 17.6 & 86.2 & 61.1 & 45.6 & 71.2 & 39.3 & 23.6 & 30.1 & 45.2 & 39.8\\
 & RankGPT & 55.7 & 30.8 & 20.5 & 87.2 & 62.1 & 45.6 & 84.6 & 52.6 & 35.3 & 30.7 & 45.4 & 40.6\\
 & SetR-ZS & 55.3 & 29.8 & 19.1 & 83.8 & 61.2 & 46.3 & 82.5 & 50.9 & 34.0 & 32.2 & 45.3 & 40.2\\
 & \GBR{} & \textbf{61.1} & \textbf{31.6} & \textbf{22.0} & \textbf{90.2} & \textbf{64.8} & \textbf{49.8} & \textbf{87.2} & \textbf{54.0} & \textbf{37.0} & \textbf{35.2} & \textbf{47.4} & \textbf{42.1}\\
\bottomrule\end{tabular}
\caption{Main results across four retrievers on three Wikipedia multi-hop benchmarks ($n{=}1000$) and the news-domain MultiHop-RAG ($n{=}2255$). recall@5 / F1 / EM; bold = best per retriever$\times$benchmark$\times$metric. MultiHop-RAG recall@5 is lower in absolute terms because each query averages $\approx$2.7 required gold chunks, so per-query recall aggregates several harder targets. Every \GBR{} recall@5 entry is significantly higher than all four baselines ($p{<}.001$, paired bootstrap $B{=}10{,}000$; per-cell margins in Appendix~G).}
\label{tab:main}\end{table*}

\textbf{Main results.} Table~\ref{tab:main} reports all four retrievers on the
three Wikipedia multi-hop benchmarks and the news-domain MultiHop-RAG. \GBR{}
ranks first on recall@5 in every one of the $4{\times}4{=}16$
retriever$\times$benchmark cells, and is best or tied on F1/EM in nearly all.
On the three Wikipedia benchmarks, over all $4{\times}3{\times}4{=}48$
baseline comparisons \GBR{} wins 48/48 on recall@5 (all $p{<}.001$) and, on F1,
wins 40 and ties 8 with \emph{zero} losses: no baseline significantly beats
\GBR{} on any cell or metric (all eight F1 ties are against RankGPT or
SetR-ZS). Averaged over the sixteen
cells, \GBR{} also attains the highest F1 and EM ($49.9$/$37.7$ vs.\ next-best
RankGPT's $47.7$/$35.7$). On MultiHop-RAG \GBR{} again
leads recall@5 on every retriever ($+3.0$ to $+3.8$ over the next-best baseline,
all $p{<}.001$). \GBR{} wins even on the graph-free Dense retriever and gains on top
of the graph retrievers, so its benefit is orthogonal to the retrieval mechanism.

\textbf{Where standard rerankers hurt.} The cross-encoder falls below the
no-rerank base on 10 of the 16 multi-hop cells (e.g.\ 2Wiki $80.5{\to}75.2$ on
PropRAG). RankGPT hovers near base on the Wikipedia PropRAG pools except 2Wiki and
recovers more on weaker-ordered ones, yet in every cell it stays significantly
behind \GBR{} (Appendix~G)---confirming diagnosis~(iii).

\textbf{Single-hop (non-regression).} On NQ and PopQA, where there is no bridge,
\GBR{} closes its gate and reduces to GB-core. It still leads recall@5 on both
(NQ $65.0$, PopQA $62.0$; Table~10 in Appendix~C) and is never significantly
worse than any baseline on F1 (the one baseline lead, the cross-encoder on
PopQA F1/EM, is not significant).

\section{Analysis}
\label{sec:analysis}
\textbf{Mechanism.} To see what drives \GBR{}, we fix the candidate pool and
vary only the selection mechanism: no-chain (the SetR-style information-requirement
selection) $\to$ chain (GB-core: bridge recovery and chaining) $\to$ resolve (full
\GBR{}, adds entity grounding). Table~\ref{tab:abl} reports this on the Dense
retriever. \GBR{}'s bridge-aware selection (hop-by-hop decomposition plus explicit
entity chaining) improves over no-chain's relevance/coverage selection on all
three benchmarks (F1 $+2.3$/$+2.1$/$+2.5$ on
MuSiQue/HotpotQA/2Wiki; recall@5 $+3.1$ to $+3.5$; all significant), and the gap
holds at every hop depth, including the deepest 4-hop MuSiQue queries
(Figure~3, Appendix~D). Grounding (resolve) then adds a smaller,
\emph{LLM-free} gain, examined next.

\begin{table}[tb]
\centering\small
\begin{tabular}{lccc}
\toprule
Variant & MuSiQue & HotpotQA & 2Wiki \\
\midrule
no-chain & 58.5/29.9 & 90.0/64.0 & 74.7/44.1 \\
+chain   & 61.6/32.2 & 93.1/66.1 & 78.2/46.6 \\
+resolve & \textbf{62.1/33.3} & \textbf{93.3/66.1} & \textbf{78.4/47.1} \\
\bottomrule
\end{tabular}
\caption{Mechanism ablation on Dense (recall@5 / F1). no-chain = SetR-style;
+chain = GB-core; +resolve = full \GBR{}. Chaining drives the gain; grounding adds a
small residual. A separate run: F1 differs by $\le0.2$ from Table~\ref{tab:main}
(reader-run variance), recall@5 identical.}
\label{tab:abl}
\end{table}

\textbf{What grounding recovers.} Isolated in the chain$\to$resolve step
(Table~11, Appendix~E), grounding alters the top-5 on just $7.7\%$ of queries
and costs no LLM call, yet its effect is directionally unambiguous: it \emph{adds}
gold on $32$ queries and \emph{removes} gold on $11$ of the $3{,}000$ queries (net $+21$
gold passages; two-sided sign test $p{=}.002$), and its pooled per-query recall@5 gain
($+0.30$ points) is itself significant under the same paired bootstrap as the main
results ($p{=}.0002$; on the most bridge-heavy MuSiQue alone, $+0.51$, $p{=}.016$).
The gold it recovers is the \emph{most} query-invisible: median gold--query
overlap $0.039$ versus $0.065$ for average gold, and $72\%$ of the recovered gold
has near-zero query overlap ($<0.05$) against $38\%$ of gold at large, a
$1.9\times$ concentration on the bridges query matching cannot reach ($n{=}32$;
grounding step only, distinct from Figure~\ref{fig:c1}b). The small \emph{aggregate} gain over
chaining (Table~\ref{tab:abl}) reflects a small denominator, not a weak mechanism:
of the gold chaining still misses on Dense, $68\%$ lies outside the top-50 pool
(beyond any fixed-pool method), and $64\%$ of the in-pool residual has its bridge
entity never named in the chain, a failure upstream of grounding; where
grounding's preconditions hold (the chain names a corpus-rare bridge entity that
occurs in the gold), it recovers $63\%$ of the affected gold passages ($31/49$). The gate needs no per-corpus tuning: sweeping
$\theta\in[2,\infty)$ and $a\in\{1,2,3\}$ moves recall@5 by $\le1.2$ points
(Appendix~E).

\textbf{Coverage and recovery.} SetR's central claim is that good selection
maximizes information \emph{coverage}, not relevance---but coverage of a query's
gold within the top-$k$ is, operationally, recall@$k$. \GBR{}'s recall@5 margin over SetR-ZS
is therefore already a win on the set-selection criterion: the gap is positive on
\emph{all} sixteen retriever$\times$benchmark cells, by $+2.2$ to $+7.4$ points,
with 95\% bootstrap CIs lying entirely above zero (Figure~4,
Appendix~G). The margin survives the strictest accounting: on
\emph{complete} support@5 (every gold passage of the query in the top-5), \GBR{}
is highest in all sixteen cells (Wikipedia mean $62.2$ vs.\ next-best $56.5$;
MultiHop-RAG $9.5$ vs.\ $7.5$; Table~16, Appendix~J). Recovery analysis explains \emph{why}: the gold \GBR{} adds
(present in its top-5 but not base's) has \emph{lower} query overlap than the
average gold on all three Wikipedia benchmarks (full \GBR{} over base; median
Jaccard $0.036{<}0.044$ / $0.077{<}0.101$ / $0.043{<}0.067$ on
MuSiQue/HotpotQA/2Wiki; Figure~\ref{fig:c1}b)---precisely the
query-invisible gold that relevance rerankers leave behind. On MultiHop-RAG, by
contrast, the added gold is \emph{not} more invisible than average ($0.044$ vs.\ $0.042$): consistent with its multi-evidence structure, \GBR{}'s gain there is broad
coverage of the several gold chunks a query requires rather than selective recovery
of a single invisible bridge. Its margin over SetR-ZS here reflects the chaining prompt: consistent with Stage~2's
single-bridge design, the step is nearly inert on this multi-evidence
benchmark (removing it changes recall@5 by $\le0.14$). We attribute the margin to the hop-by-hop decomposition covering the required chunks
more completely than SetR's flat requirement listing: MultiHop-RAG evidences
chain-conditional coverage, while bridge recovery is evidenced on Wikipedia and
by the causal probe. The win also holds on SetR's own benchmark: \GBR{} beats the SetR-style
selector on every retriever (Figure~4) and on all three question types
(Appendix~I).

\textbf{When \GBR{} acts.} Across the
twelve Wikipedia multi-hop cells it changes the top-5 gold count, relative to
the no-rerank base, on only about a quarter of queries: it \emph{adds} gold on $22.0\%$ and \emph{removes} gold on just $2.6\%$ (the
rest unchanged), a help-to-hurt ratio of $8.4{:}1$; against SetR-ZS's selection
the ratio is $3.5{:}1$. Degradations are rare and shallow: $96\%$ drop only a single gold passage.

\textbf{Ceiling.} How much reranking headroom remains? Compared
against an oracle selection over the fixed top-50 pool, \GBR{} realizes
$79$--$97\%$ of the achievable recall@5 (PropRAG and Dense cells), and much of the
unrecovered residual lies outside the top-50 pool entirely: $59.2\%$ of the
missed gold, under a uniform accounting across the twelve Wikipedia cells
(per-cell $25.0$--$89.8\%$; Table~15, Appendix~J)---the hardest
query-invisible bridges. The in-pool headroom is
bounded, not exhausted: on MuSiQue/PropRAG \GBR{} closes $26\%$ of the
base-to-oracle gap. Pushing beyond therefore requires changing the pool (re-retrieval) alongside
better selection (Appendix~H gives a recovered bridge and an out-of-pool
failure).

\textbf{From recall to answers.} The recall@5 gains transfer only partly to F1/EM
because the reader is a second bottleneck. Conditional on \GBR{} placing
\emph{all} gold in the top-5, the 14B reader still extracts only $64$--$72$ F1
(MuSiQue/HotpotQA/2Wiki) and almost nothing ($\le11$ F1; not shown) when the gold is absent:
retrieval is necessary but not sufficient. Because the ceiling is the reader, the \emph{same}
retrieval gain transfers further as the reader strengthens ($14$--$20$ more F1 under 14B than 7B given all gold in the top-5; Table~9,
Appendix~B): end-task F1 understates the retrieval gain.

\textbf{Backbone robustness.} The bridge failure is not an artifact of the 14B
backbone. With GPT-4o---a frontier, different-family model---as the reranking LLM
(Dense, $n{=}300$; Table~7, Appendix~B), GB-core still lifts recall@5 by $+8.5$
to $+11.2$ over base (helping $204$ queries, hurting $7$ of $900$): the bridge headroom persists at frontier scale. At the opposite
end, with a weaker Qwen2.5-7B backbone \GBR{} stays best in all nine
retriever$\times$benchmark cells (mean $+5.9$ over base, all $p{<}.001$) while
SetR-ZS falls \emph{below} base in five of the nine
(Appendix~B).

\textbf{Efficiency.} Per-query token usage (Table~6,
Appendix~A): the three LLM rerankers prefill a similar input
($3.0$--$3.2$k tokens, dominated by the 50-passage pool), so \GBR{}'s advantage is in
decoding---a compact $62$-token chain versus RankGPT's $214$-token $50$-item
permutation ($3.5\times$ fewer); Stage~2 adds zero LLM tokens. Simpler same-backbone alternatives do worse: reading all 50 candidates drops
F1 by $3.1$--$5.5$, chain-direct answering by $17.9$--$21.8$, and an
IRCoT-style re-retrieval loop (${\sim}7$ calls/query) \emph{lowers} recall@5
by $0.7$ (Appendix~J). Finally, \GBR{} is \emph{training-free}, whereas SetR distills from 40K
teacher-labeled examples.

\section{Conclusion}
We diagnosed multi-hop reranking failure as the query-invisible bridge and
prescribed \GBR{}, a training-free, single-call, retriever-orthogonal
reranker that recovers the bridge and grounds it with corpus statistics.
Across four retrievers and six benchmarks it improves recall@5 (significantly
on every multi-hop cell), never significantly loses on F1, and surpasses a
zero-shot set selector.

\section{Limitations}
We fix one embedder--reader backbone (e5 + Qwen2.5), claiming no absolute
state of the art; Qwen2.5-7B reproduces \GBR{}'s advantage, and GPT-4o, a different family,
reproduces the bridge (GB-core) gain (Table~7, Appendix~B). The diagnosis signal is encoder-robust (\S\ref{sec:diag}), but \GBR{}'s gains are
untested under other embedders; the probe covers two benchmarks and one
cross-encoder; all corpora are English. Multi-hop recall@5 gains are large and uniformly significant; F1/EM gains are
moderate (a few ties, never a significant loss), further mediated by the
reader. \GBR{} spends one LLM call per query, and its grounding assumes named-entity
bridges: unnamed events, paraphrased or common-noun bridges, and entity-poor
corpora fall outside its reach (\GBR{} degrades to GB-core); the absolute
$\df$ gate may need a relative cutoff at web scale. Finally, SetR-ZS is our within-setup
reimplementation, not the released model. The out-of-pool residual of \S\ref{sec:analysis} points to one next step:
bridge-driven re-retrieval with the bridge as a \emph{query}.

\section*{Acknowledgments}
This work was supported by the Institute of Information \& Communications
Technology Planning \& Evaluation (IITP) grant funded by the Korea government
(MSIT) (No.~RS-2026-25519802, Development of an Intelligent AI Agent Based on
On-Premise sLLM and Graph RAG for Financial Compliance Risk Management).

\bibliography{gbr}

\clearpage
\appendix
\section{Efficiency: per-query token costs}
\label{app:tok}
Table~\ref{tab:tok} gives the measured per-query token breakdown
(PropRAG/MuSiQue, $n{=}150$) behind the efficiency comparison in the Analysis
(\S\ref{sec:analysis}): prefill is similar across the LLM rerankers, so \GBR{}'s
advantage is entirely in the decoded output, and Stage~2 grounding costs no LLM
tokens.

\begin{table}[h]
\centering\small\setlength{\tabcolsep}{4pt}
\begin{tabular}{lcccc}
\toprule
Method & rerank in & rerank out & reader in & training \\
\midrule
base / bge & 0 & 0 & 1419 & --- / supervised \\
RankGPT & 3067 & 214 & 1419 & none \\
SetR-ZS & 3043 & 79 & 1419 & none \\
\GBR{} & 3219 & \textbf{62} & 1419 & \textbf{none} \\
SetR (orig.) & --- & --- & --- & 40K distill \\
\bottomrule
\end{tabular}
\caption{Per-query tokens (PropRAG/MuSiQue, $n{=}150$), measured with each
method's exact prompts; reader in includes the reader's one-shot demonstration.
\GBR{} decodes the fewest rerank tokens and needs no training.}
\label{tab:tok}
\end{table}

\section{Backbone generalization: scale}
\label{app:gen7b}
Our main results fix the LLM backbone, used for both the Grounded Bridge reranking
call (Stage~1) and the reader, to Qwen2.5-14B. Complementing the frontier-LLM
(GPT-4o) result discussed in the body (Table~\ref{tab:gpt4o} below), we probe the
weaker end of the axis.

\begin{table}[h]
\centering\small
\setlength{\tabcolsep}{5pt}
\begin{tabular}{lccc}
\toprule
Dense, GPT-4o & base & GB-core & $\Delta$ \\
\midrule
MuSiQue  & 54.2 & \textbf{65.4} & $+11.2$ \\
HotpotQA & 86.8 & \textbf{95.3} & $+8.5$ \\
2Wiki    & 70.8 & \textbf{80.7} & $+9.9$ \\
\bottomrule
\end{tabular}
\caption{Frontier-LLM generalization: recall@5 with GPT-4o as the reranking LLM on
the Dense retriever ($n{=}300$). GB-core is the chaining stage of \GBR{} (grounding
omitted; selection only, no reader). The bridge gain over base persists at frontier
scale (help/hurt $204$/$7$ over the three benchmarks).}
\label{tab:gpt4o}
\end{table}

\noindent To check that \GBR{}'s advantage is
not an artifact of LLM scale, we re-run the full pipeline with a smaller
Qwen2.5-7B-Instruct backbone, holding the retriever and the candidate pool fixed
(so the no-rerank base recall@5, which depends only on the pool, is unchanged).
Because recall@5 reflects the reranker's selection rather than the reader,
Table~\ref{tab:gen7b} isolates how reranking quality degrades with a weaker LLM; it
reports recall@5 for the three retrievers with a complete 7B sweep (PropRAG, Dense,
HopRAG) across the three multi-hop benchmarks; the HippoRAG2 7B sweep is
incomplete and therefore not reported. \GBR{} remains the best reranker in
\emph{every} one of the nine cells (mean $+5.9$ recall@5 over base, all $p{<}.001$
by paired bootstrap), and its margin over SetR-ZS is preserved (mean $+6.1$). The
effect is robustness, not just magnitude: with the weaker LLM the coverage selector
SetR-ZS drops \emph{below} the no-rerank base in five of the nine cells (on
MuSiQue and HotpotQA), whereas \GBR{} stays uniformly and significantly positive. An explicit,
entity-grounded bridge transfers across LLM scale where coverage-based selection
does not.

\begin{table}[h]
\centering\small
\setlength{\tabcolsep}{4pt}
\begin{tabular}{llccc}
\toprule
Retriever & Benchmark & base & SetR-ZS & \GBR{} \\
\midrule
\multirow{3}{*}{PropRAG} & MuSiQue & 60.8 & 57.8 & \textbf{66.1} \\
 & HotpotQA & 89.3 & 86.1 & \textbf{93.1} \\
 & 2Wiki & 80.5 & 81.9 & \textbf{87.0} \\
\midrule
\multirow{3}{*}{Dense} & MuSiQue & 55.2 & 53.4 & \textbf{60.3} \\
 & HotpotQA & 87.1 & 85.5 & \textbf{90.8} \\
 & 2Wiki & 70.9 & 73.0 & \textbf{76.8} \\
\midrule
\multirow{3}{*}{HopRAG} & MuSiQue & 51.0 & 52.4 & \textbf{59.2} \\
 & HotpotQA & 87.5 & 86.1 & \textbf{91.4} \\
 & 2Wiki & 71.9 & 76.3 & \textbf{82.2} \\
\bottomrule
\end{tabular}
\caption{Backbone-scale generalization (recall@5) with a smaller
Qwen2.5-7B-Instruct LLM (reranker and reader); retriever and pool held fixed.
\GBR{} is best in all nine cells; SetR-ZS falls below base in five.}
\label{tab:gen7b}
\end{table}

\noindent\textbf{Reader yield and recall$\to$F1 transfer.} Table~\ref{tab:yield}
isolates why recall@5 gains transfer only partly to F1 (Analysis, ``From recall to
answers''). It reports the \emph{reader yield} (mean QA F1 on the queries where all
gold is in the top-5) under the 7B and 14B readers. Two things stand out. Within a
reader, base and \GBR{} reach a comparable yield (each over its own
all-gold-in-top-5 subset), so the cap on F1 is the reader,
not the selector. Across readers, the 14B yield exceeds the 7B yield by
$14$--$20$ points under the same all-gold condition (for base the top-5 is
pool-determined, hence identical across readers), so an equal recall@5
improvement converts to more end-task F1 as the reader strengthens.

\begin{table}[h]
\centering\small\setlength{\tabcolsep}{6pt}
\begin{tabular}{llccc}
\toprule
Reader & Method & MuSiQue & HotpotQA & 2Wiki \\
\midrule
\multirow{2}{*}{Qwen2.5-7B}  & base   & 42.0 & 55.5 & 49.8 \\
                             & \GBR{} & 45.9 & 57.3 & 49.6 \\
\midrule
\multirow{2}{*}{Qwen2.5-14B} & base   & 61.5 & 72.9 & 63.7 \\
                             & \GBR{} & 65.5 & 71.6 & 64.0 \\
\bottomrule
\end{tabular}
\caption{Reader yield: QA F1 \emph{conditional on all gold being in the top-5}
(Dense, $n{=}1000$). Within a reader, base and \GBR{} yields are comparable (the F1
ceiling is the reader, not the selector); across readers, the all-gold condition
yields $14$--$20$ more F1 points under 14B, so recall@5 gains transfer further as
the reader improves.}
\label{tab:yield}
\end{table}

\section{Single-hop non-regression}
\label{app:single}
Table~\ref{tab:single} gives the full single-hop results discussed in
\S\ref{sec:exp}: with no bridge, \GBR{} closes its gate and reduces to GB-core,
still leading recall@5 on NQ and PopQA and never significantly worse than any
baseline on F1.

\begin{table}[h]\centering\footnotesize\setlength{\tabcolsep}{4pt}
\begin{tabular}{l ccc ccc}
\toprule
& \multicolumn{3}{c}{NQ} & \multicolumn{3}{c}{PopQA}\\
\cmidrule(lr){2-4}\cmidrule(lr){5-7}
Method & R@5 & F1 & EM & R@5 & F1 & EM\\\midrule
base & 63.5 & 53.4 & 39.0 & 53.7 & 54.6 & 39.3\\
bge & 48.8 & 48.9 & 35.6 & 58.4 & \textbf{57.4} & \textbf{42.5}\\
RankGPT & 57.2 & 52.3 & 38.3 & 58.9 & 55.7 & 40.6\\
SetR-ZS & 64.0 & 52.1 & 38.1 & 55.0 & 54.8 & 39.7\\
\GBR{} & \textbf{65.0} & \textbf{54.8} & \textbf{40.3} & \textbf{62.0} & 56.1 & 40.9\\
\bottomrule\end{tabular}
\caption{Single-hop results (PropRAG, recall@5 / F1 / EM, $n{=}1000$). \GBR{} closes its gate (GB-core); non-regression holds.}
\label{tab:single}\end{table}

\section{Hop-depth breakdown}
\label{app:hop}
\begin{figure}[h]
\centering
\includegraphics[width=0.85\columnwidth]{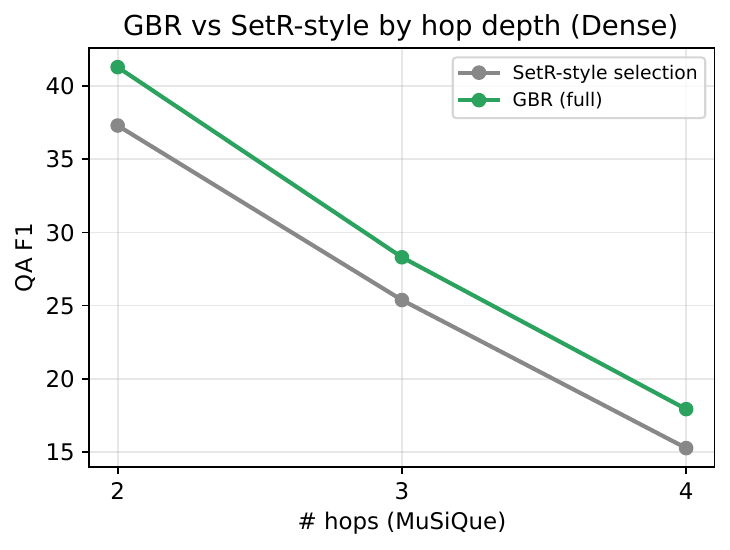}
\caption{\GBR{}'s advantage over SetR-style selection (QA F1) holds across hop
depths, including the deepest 4-hop MuSiQue queries (Dense).}
\label{fig:hop}
\end{figure}

Figure~\ref{fig:hop} splits the mechanism ablation of \S\ref{sec:analysis} by
MuSiQue hop depth (Dense retriever): \GBR{}'s advantage over the SetR-style
no-chain selection holds at every depth, including the deepest 4-hop queries.

\section{Grounding step: breakdown and gate sensitivity}
\label{app:gate}
Table~\ref{tab:grounding} gives the per-benchmark breakdown of the grounding
step (chain$\to$resolve) analyzed in \S\ref{sec:analysis} (``What grounding
recovers''). Measured against MuSiQue's decomposition annotations (PropRAG,
$n{=}1000$), the Stage-1 chain names at least one annotated bridge for $65\%$
of queries (all bridges: $41\%$); bridge \emph{naming}, not index lookup, is
the binding step, consistent with the residual analysis of \S\ref{sec:analysis}.
Operationalizing Stage~2's precondition exactly (every annotated bridge surface
present in the corpus entity index), $81.4\%$ of MuSiQue and $77.4\%$ of 2Wiki
bridge queries qualify; \GBR{}'s recall@5 gain over the retriever is $+7.0$
(MuSiQue) / $+10.2$ (2Wiki) inside this group and still $+3.5$ / $+5.9$ outside
it, since Stage-1 chaining does not require a named-entity bridge; only the
optional Stage~2 does.

\paragraph{Grounding vs.\ re-scoring.} An alternative to index grounding is to
re-score the pool with the cross-encoder after appending the Stage-1 chain
entities to the query. This improves the CE markedly (recall@5
$57.5{\to}61.7$ / $87.2{\to}90.1$ / $75.2{\to}86.0$ on MuSiQue/HotpotQA/2Wiki,
PropRAG pools), confirming the diagnosis a third way, yet it stays $4.4$--$5.5$
points below \GBR{} ($67.2$/$94.5$/$90.7$) while replacing an LLM-free lookup
with $50$ CE inferences per query; a df-gated variant is no better
($60.3$/$89.5$/$85.0$). Citation-grounded selection outperforms re-scoring even
with the predicted bridge revealed.

\begin{table}[h]
\centering\small\setlength{\tabcolsep}{4pt}
\begin{tabular}{lcccc}
\toprule
Benchmark & fires & $+$gold q & $-$gold q & net gold \\
\midrule
MuSiQue  & 10.6\% & 2.1\% & 0.9\% & $+12$ \\
HotpotQA &  4.8\% & 0.5\% & 0.1\% & $+4$ \\
2Wiki    &  7.7\% & 0.6\% & 0.1\% & $+5$ \\
\midrule
Overall  &  7.7\% & 1.1\% & 0.4\% & $+21$ \\
\bottomrule
\end{tabular}
\caption{Grounding step (chain$\to$resolve) on Dense, $n{=}1000$. ``fires'' = top-5
changed; $\pm$gold q = queries gaining/losing gold. It acts rarely but adds gold
$2.9\times$ more often than it removes any ($32$ vs.\ $11$ queries overall; sign test
$p{=}.002$), and the recovered gold is more query-invisible than average (median
overlap $0.039$ vs.\ $0.065$).}
\label{tab:grounding}
\end{table}

The grounding step's selection is LLM-free, so its recall@5 can be recomputed
deterministically for any gate from the frozen chain and corpus-entity index: no
reader, no GPU. Table~\ref{tab:gate} sweeps the specificity cap $\theta$ (the
$\df$ upper bound) at the default insert cap $a{=}1$; the default $(\theta{=}5,a{=}1)$
reproduces the \emph{+resolve} recall@5 of Table~\ref{tab:abl} exactly. Across the
entire range recall@5 moves by at most $0.5$ points per benchmark, and the full
$\theta{\times}a$ grid ($a\in\{1,2,3\}$) spans at most $1.2$ points. The gate is a
conservative guard rather than a tuned knob: at $\theta{=}5$ it already admits
$97$--$98\%$ of distinct corpus entities, and even removing the upper bound
($\theta{=}\infty$) barely changes the result. No per-dataset tuning is used or
needed.

\begin{table}[h]
\centering\small\setlength{\tabcolsep}{5pt}
\begin{tabular}{lcccccc}
\toprule
$\theta$ (at $a{=}1$) & 2 & 3 & \textbf{5} & 10 & 20 & $\infty$ \\
\midrule
MuSiQue  & 61.8 & 62.1 & \textbf{62.1} & 62.3 & 62.0 & 62.1 \\
HotpotQA & 93.3 & 93.2 & \textbf{93.3} & 93.2 & 93.2 & 93.1 \\
2Wiki    & 78.3 & 78.4 & \textbf{78.4} & 78.3 & 78.3 & 78.2 \\
\bottomrule
\end{tabular}
\caption{Grounding-gate sensitivity (recall@5, Dense, $n{=}1000$). Sweeping the $\df$
cap $\theta$ at the default $a{=}1$ shifts recall@5 by $\le0.5$ points per
benchmark; the full $\theta{\times}a$ grid spans $\le1.2$. Bold = default
$(\theta{=}5)$, which reproduces Table~\ref{tab:abl}.}
\label{tab:gate}
\end{table}

\section{Prompts}
\label{app:prompt}
All LLM methods share the backbone and render the candidate block
\texttt{\{candidates\}} identically: the $N{=}50$ pool, one passage per line as
``\texttt{[i] title: text}''. We give each method's prompt below, verbatim up to
typesetting (dashes, quotes, and the parenthesized inline examples).

\subsection{Grounded Bridge (Stage~1)}
Stage~1 issues a single zero-shot call (temperature $0$) with the system and user
messages below. \GBR{} reads the cited passage numbers and the
chain string from the returned JSON. The instruction to read values only from the
candidate texts keeps the chain grounded in the pool rather than in parametric
knowledge.

\paragraph{System.} \itshape You select a SET of passages that TOGETHER provide all
evidence to answer a MULTI-HOP question. Answering requires chaining facts ACROSS
passages: one passage gives an intermediate entity/fact, and ANOTHER passage---which
may NOT contain the question's keywords---provides the next step about that
intermediate entity. Your job is COVERAGE: pick passages that cover EVERY reasoning
step.\upshape

\paragraph{User.} \itshape Question: \{q\}\upshape\ followed by
\texttt{\{candidates\}}, the preamble \emph{``Solve this as a CHAIN over the
candidates (do NOT use outside knowledge; read values only from the candidate
texts):''}, and the instructions:
\begin{enumerate}\setlength{\itemsep}{1pt}
\item Decompose the question into ordered hops.
\item For the FIRST hop, find the candidate that answers it; write its number AND
the intermediate ENTITY/VALUE you READ FROM that candidate (e.g.\ \texttt{h1: [8] ->
designer = Ralph Rapson}).
\item For the NEXT hop, USE that intermediate entity to find the candidate that
continues the chain---it may NOT contain the question's keywords; match on the
intermediate entity instead (e.g.\ \texttt{h2: [23] -> Ralph Rapson died in
Minneapolis}).
\item Continue hop by hop until the final answer is supported.
\end{enumerate}
\noindent Select the candidate numbers used across ALL hops (up to $5$), then respond
only with JSON \texttt{\{"chain":["h1: [n] -> ...", "h2: [n] -> ..."],
"selected":[n,...]\}}.

\subsection{RankGPT}
The listwise baseline uses the verbatim RankGPT permutation prompt over the
single $50$-passage window. System: \emph{You are RankGPT, an intelligent assistant
that can rank passages based on their relevancy to the query.} User: \emph{I will
provide you with 50 passages\ldots{} Rank the passages based on their relevance to
query: \{q\}}, followed by \texttt{\{candidates\}} and \emph{Rank the 50 passages
above\ldots{} The output format should be {[]} > {[]}, e.g., {[1]} > {[2]}. Only
response the ranking results, do not say any word or explain.} We take the top-5 of
the returned permutation.

\subsection{SetR-ZS}
SetR-ZS runs SetR's information-requirement identification (IRI) instructions verbatim,
zero-shot on our backbone, embedded in the candidate scaffold shared by all our
LLM methods (no bridge cue). System: \emph{You are RankLLM, an
intelligent assistant that can rank and select passages based on their relevancy to
the query.} User: \texttt{\{candidates\}} then \emph{Query: \{q\}}\ and:
\emph{Step~1. Please list up the information requirements to answer the query.
Step~2. for each requirement in Step~1, find the passages that has the information
of the requirement. Step~3. Choose the passages that mostly covers clear and
diverse informations to answer the query. Number of passages is unlimited.} The
model returns \texttt{\{"selected":[n,...]\}} and we take its first five.

\section{Per-cell significance}
\label{app:sig}
\begin{figure}[h]
\centering
\includegraphics[width=0.85\columnwidth]{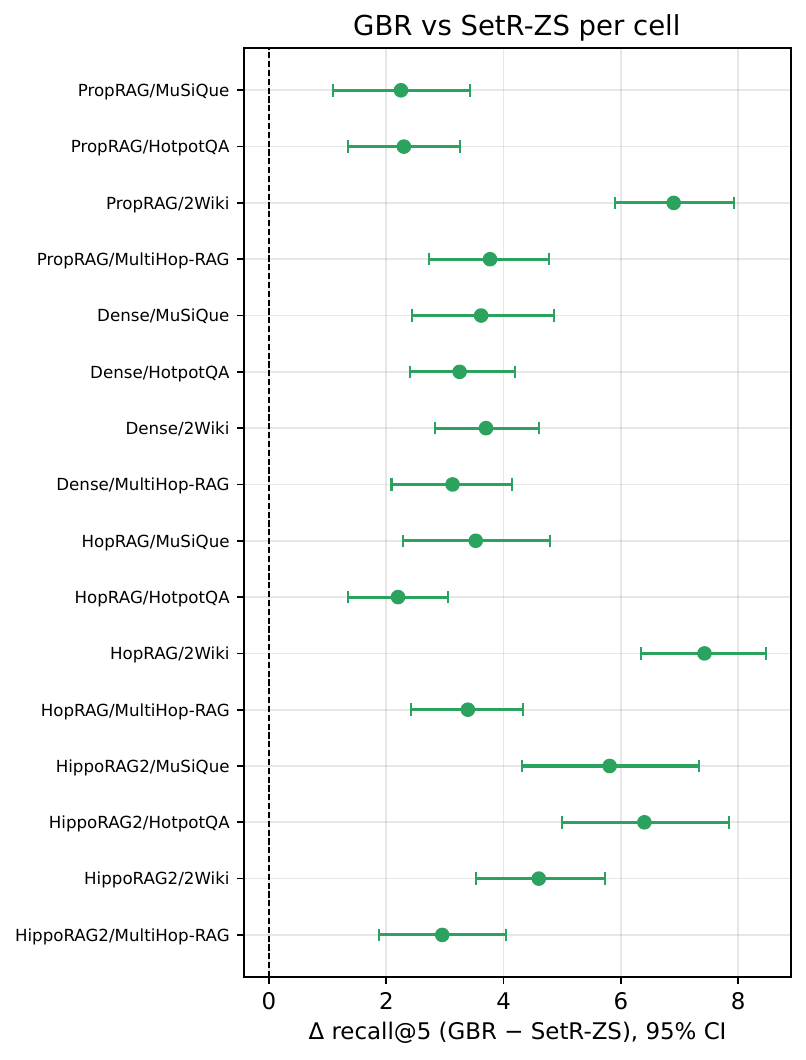}
\caption{\GBR$-$SetR-ZS recall@5 (95\% bootstrap CI) per retriever$\times$benchmark.
All intervals lie above zero.}
\label{fig:forest}
\end{figure}

Table~\ref{tab:sig} reports the recall@5 improvement of \GBR{} over each baseline
on every retriever$\times$benchmark cell, with significance from a paired bootstrap
($B{=}10{,}000$, seed fixed). All $48$ Wikipedia multi-hop and all $16$
MultiHop-RAG comparisons are positive and significant at $p{<}.001$; there are no
ties or losses on recall@5. On QA F1, across the $48$
Wikipedia comparisons the tally is $40$ significant wins, $8$ ties, and $0$ losses.
Figure~\ref{fig:forest} plots the \GBR$-$SetR-ZS recall@5 differences with their
bootstrap confidence intervals.

\begin{table}[h]
\centering\footnotesize\setlength{\tabcolsep}{3pt}
\begin{tabular}{llcccc}
\toprule
Retriever & Bench & base & bge & RankGPT & SetR-ZS \\
\midrule
\multirow{4}{*}{PropRAG} & MuSiQue & $+6.4$ & $+9.7$ & $+7.3$ & $+2.2$ \\
 & HotpotQA & $+5.1$ & $+7.2$ & $+5.1$ & $+2.3$ \\
 & 2Wiki & $+10.2$ & $+15.4$ & $+1.9$ & $+6.9$ \\
 & MHRAG & $+5.4$ & $+8.7$ & $+8.1$ & $+3.8$ \\
\midrule
\multirow{4}{*}{Dense} & MuSiQue & $+7.0$ & $+6.1$ & $+5.3$ & $+3.6$ \\
 & HotpotQA & $+6.2$ & $+7.2$ & $+5.8$ & $+3.2$ \\
 & 2Wiki & $+7.4$ & $+7.3$ & $+2.1$ & $+3.7$ \\
 & MHRAG & $+3.8$ & $+7.3$ & $+7.4$ & $+3.1$ \\
\midrule
\multirow{4}{*}{HopRAG} & MuSiQue & $+10.1$ & $+6.6$ & $+4.2$ & $+3.5$ \\
 & HotpotQA & $+6.0$ & $+7.0$ & $+4.2$ & $+2.2$ \\
 & 2Wiki & $+12.6$ & $+13.0$ & $+1.7$ & $+7.4$ \\
 & MHRAG & $+3.3$ & $+8.3$ & $+7.1$ & $+3.4$ \\
\midrule
\multirow{4}{*}{HippoRAG2} & MuSiQue & $+11.5$ & $+6.0$ & $+5.4$ & $+5.8$ \\
 & HotpotQA & $+15.2$ & $+4.0$ & $+3.0$ & $+6.4$ \\
 & 2Wiki & $+9.8$ & $+16.0$ & $+2.6$ & $+4.6$ \\
 & MHRAG & $+5.9$ & $+5.1$ & $+4.4$ & $+3.0$ \\
\bottomrule
\end{tabular}
\caption{\GBR$-$baseline recall@5 ($\Delta$, points) per cell. Every comparison is
positive and significant at $p{<}.001$ (paired bootstrap,
$B{=}10{,}000$): $48/48$ on the three Wikipedia multi-hop benchmarks and $16/16$
on MultiHop-RAG, with no ties or losses.}
\label{tab:sig}
\end{table}

\section{Qualitative examples}
\label{app:cases}
\paragraph{Recovered bridge (success).} For the MuSiQue query \emph{``Who was in
charge of the place where Castricum is located?''} (Dense pool), the
place, North Holland, is
the bridge and is absent from the query. \GBR{}'s chain reads
\texttt{h1: [1] -> North Holland} (Castricum is in North Holland) and
\texttt{h2: [41] -> Johan Remkes}, citing the rank-$41$ pool passage about the
provincial commissioner, a passage that never mentions ``Castricum.'' A relevance reranker
leaves this query-invisible passage near the bottom of the pool; \GBR{} promotes it
into the top-5 via the bridge entity.

\paragraph{Outside the pool (failure).} For \emph{``What county is Erik Hort's
birthplace a part of?''} (answer: Rockland County), the required hop-2 passage
(\emph{Montebello, New York}) is not in the retriever's top-50 at all. No reranker
over a fixed pool can recover it; closing this residual requires bridge-driven
re-retrieval, consistent with the ceiling analysis in the main text.

\section{MultiHop-RAG by question type}
\label{app:qtype}
MultiHop-RAG annotates each query as \emph{inference}, \emph{comparison}, or
\emph{temporal}. Table~\ref{tab:qtype} splits recall@5 by type and retriever.
\GBR{} is the best of the three methods in all twelve type$\times$retriever cells,
confirming that the body's MultiHop-RAG result is not driven by a single question
type.

\begin{table}[h]
\centering\footnotesize\setlength{\tabcolsep}{4pt}
\begin{tabular}{llccc}
\toprule
Retriever & Type & base & SetR-ZS & \GBR{} \\
\midrule
\multirow{3}{*}{PropRAG} & inference & 25.5 & 27.9 & \textbf{31.9} \\
 & comparison & 42.4 & 41.2 & \textbf{45.2} \\
 & temporal & 31.0 & 35.5 & \textbf{38.6} \\
\midrule
\multirow{3}{*}{Dense} & inference & 30.5 & 30.8 & \textbf{33.5} \\
 & comparison & 36.8 & 37.0 & \textbf{41.1} \\
 & temporal & 33.0 & 34.9 & \textbf{37.4} \\
\midrule
\multirow{3}{*}{HopRAG} & inference & 30.0 & 31.6 & \textbf{35.0} \\
 & comparison & 38.2 & 37.9 & \textbf{41.0} \\
 & temporal & 36.4 & 34.3 & \textbf{38.0} \\
\midrule
\multirow{3}{*}{HippoRAG2} & inference & 21.9 & 26.8 & \textbf{31.0} \\
 & comparison & 36.0 & 37.3 & \textbf{39.9} \\
 & temporal & 29.6 & 32.4 & \textbf{34.0} \\
\bottomrule
\end{tabular}
\caption{MultiHop-RAG recall@5 by question type. \GBR{} leads in all twelve
type$\times$retriever cells ($n{=}816$/$856$/$583$ for
inference/comparison/temporal).}
\label{tab:qtype}
\end{table}

\section{Error accounting and same-backbone alternatives}
\label{app:acct}
\paragraph{Uniform miss accounting.} Table~\ref{tab:breakdown} decomposes,
with one denominator (all gold instances per cell), where gold ends up under
\GBR{} across the twelve Wikipedia cells: inside the top-5, missed because it
lies outside the top-50 pool, or in the pool but dropped. Overall ($28{,}472$
gold instances) \GBR{} places $76.6\%$ in its top-5; of the missed gold,
$59.2\%$ is outside the pool versus $40.8\%$ in-pool-but-dropped, and $75.4\%$
of queries have every supporting passage inside the pool.

\begin{table}[h]
\centering\small\setlength{\tabcolsep}{4pt}
\begin{tabular}{llcccc}
\toprule
Retriever & Bench & in@5 & m-out & m-in & all-in-pool \\
\midrule
\multirow{3}{*}{PropRAG} & MuSiQue & 62.7 & 47.7 & 52.3 & 65.6 \\
 & HotpotQA & 94.5 & 25.5 & 74.5 & 97.4 \\
 & 2Wiki & 89.4 & 41.2 & 58.8 & 89.9 \\
\midrule
\multirow{3}{*}{Dense} & MuSiQue & 58.3 & 60.4 & 39.6 & 51.9 \\
 & HotpotQA & 93.3 & 41.8 & 58.2 & 94.7 \\
 & 2Wiki & 74.2 & 89.8 & 10.2 & 59.1 \\
\midrule
\multirow{3}{*}{HopRAG} & MuSiQue & 56.8 & 65.2 & 34.8 & 49.0 \\
 & HotpotQA & 93.5 & 38.5 & 61.5 & 95.4 \\
 & 2Wiki & 81.7 & 71.7 & 28.3 & 72.5 \\
\midrule
\multirow{3}{*}{HippoRAG2} & MuSiQue & 56.7 & 52.8 & 47.2 & 56.9 \\
 & HotpotQA & 90.2 & 25.0 & 75.0 & 95.4 \\
 & 2Wiki & 84.9 & 73.4 & 26.6 & 76.7 \\
\midrule
\multicolumn{2}{l}{All 12 cells} & 76.6 & 59.2 & 40.8 & 75.4 \\
\bottomrule
\end{tabular}
\caption{Uniform gold accounting under \GBR{} (\%). in@5 = gold placed in the
top-5; m-out / m-in = share of \emph{missed} gold outside the top-50 pool vs.\
in-pool-but-dropped; all-in-pool = queries whose every supporting passage is in
the pool.}
\label{tab:breakdown}
\end{table}

\paragraph{Complete support.} Table~\ref{tab:complete} scores each method by
\emph{complete} support@5: the fraction of queries with \emph{every} gold
passage inside the selected top-5, the strictest selection criterion and the
one a multi-hop reader ultimately needs. \GBR{} is highest in all sixteen
cells.

\begin{table}[h]
\centering\small\setlength{\tabcolsep}{3.5pt}
\begin{tabular}{llccccc}
\toprule
Retriever & Bench & base & bge & RankGPT & SetR-ZS & \GBR{} \\
\midrule
\multirow{4}{*}{PropRAG} & MuSiQue & 31.8 & 23.7 & 31.3 & 36.4 & \textbf{39.6} \\
 & HotpotQA & 79.9 & 76.3 & 80.8 & 85.3 & \textbf{89.9} \\
 & 2Wiki & 57.1 & 45.8 & 73.2 & 63.0 & \textbf{76.7} \\
 & MH-RAG & 9.3 & 3.7 & 5.4 & 8.8 & \textbf{11.4} \\
\midrule
\multirow{4}{*}{Dense} & MuSiQue & 21.0 & 22.6 & 25.7 & 24.5 & \textbf{30.2} \\
 & HotpotQA & 75.5 & 74.2 & 77.9 & 81.1 & \textbf{87.5} \\
 & 2Wiki & 41.3 & 41.1 & 51.6 & 48.5 & \textbf{54.4} \\
 & MH-RAG & 6.2 & 4.1 & 4.8 & 6.3 & \textbf{8.2} \\
\midrule
\multirow{4}{*}{HopRAG} & MuSiQue & 18.5 & 19.4 & 26.6 & 26.1 & \textbf{31.2} \\
 & HotpotQA & 76.4 & 75.1 & 80.8 & 83.3 & \textbf{87.7} \\
 & 2Wiki & 43.0 & 41.4 & 62.1 & 53.2 & \textbf{62.9} \\
 & MH-RAG & 6.7 & 3.6 & 5.2 & 6.9 & \textbf{8.5} \\
\midrule
\multirow{4}{*}{HippoRAG2} & MuSiQue & 20.3 & 21.3 & 26.6 & 25.4 & \textbf{33.7} \\
 & HotpotQA & 57.5 & 74.3 & 77.4 & 71.0 & \textbf{82.6} \\
 & 2Wiki & 52.9 & 40.6 & 64.3 & 59.2 & \textbf{69.5} \\
 & MH-RAG & 7.5 & 3.6 & 5.5 & 7.4 & \textbf{10.1} \\
\midrule
\multicolumn{2}{l}{Wikipedia mean} & 47.9 & 46.3 & 56.5 & 54.8 & \textbf{62.2} \\
\multicolumn{2}{l}{MH-RAG mean} & 7.5 & 3.7 & 5.2 & 7.3 & \textbf{9.5} \\
\bottomrule
\end{tabular}
\caption{Complete support@5 (\% of queries with all gold in the top-5). \GBR{}
is highest in every cell; bold = best per row.}
\label{tab:complete}
\end{table}

\paragraph{Same-backbone alternatives.} Three simpler uses of the same
Qwen2.5-14B budget, measured on the PropRAG pools ($n{=}1000$ per benchmark
unless noted; MuSiQue/HotpotQA/2Wiki): (i)~\emph{reading all 50 candidates}
directly gives F1 $35.1$/$62.8$/$52.7$ versus \GBR{}'s $38.2$/$66.5$/$58.2$
(paired bootstrap $p{=}.011$/$.0008$/${<}10^{-4}$), since readers exploit long,
noisy contexts poorly; (ii)~\emph{answering directly from the Stage-1 chain}
(no reader over selected passages) collapses to $20.3$/$44.7$/$36.4$;
(iii)~an \emph{IRCoT-style interleaved loop} (the same backbone writes next-hop
queries, e5 re-retrieves; ${\sim}7$ LLM calls/query; MuSiQue, $n{=}300$) raises
pool recall by only $+1.3$pp and \emph{lowers} recall@5 by $0.7$: the backbone
misnames the next-hop entity more often than the citation chain does. Selection
over a fixed pool with a single call is thus not dominated by iterative
retrieval, full-pool reading, or chain-direct answering at this scale.

\end{document}